\documentclass[letterpaper]{article}
\usepackage[preprint]{aaai2027}
\usepackage[hyphens]{url}
\usepackage{graphicx}
\usepackage{natbib}
\usepackage{caption}
\usepackage{array}
\usepackage{booktabs}
\usepackage{multirow}
\title{TempoPlan: Programmatic Task Planning with Online Scene Adaptation\\
for Laboratory Robotics}
\author{
Zhe Liu\textsuperscript{*,1,2}, Huanbo Jin\textsuperscript{*,1,2}, Mingjian Luo\textsuperscript{*,1,2},
Zhe Wang\textsuperscript{\textdagger,1,2},\\
Zhaohui Du\textsuperscript{1,2}, Minting Pan\textsuperscript{4}, Qi Wang\textsuperscript{3},
Xiwen Cao\textsuperscript{1,2},\\
Jiaming Gu\textsuperscript{1,2}, Quan Lu\textsuperscript{1,2}, Dongzhan Zhou\textsuperscript{4}
}
\affiliations{
\textsuperscript{1}Key Laboratory of Smart Manufacturing in Energy Chemical Process, Ministry of Education,\\
East China University of Science and Technology, Shanghai, China\\
\textsuperscript{2}Department of Computer Science and Engineering,\\
East China University of Science and Technology, Shanghai, China\\
\textsuperscript{3}Department of Laboratory Medicine, Ruijin Hospital,\\
Shanghai Jiao Tong University School of Medicine, Shanghai, China\\
\textsuperscript{4}Shanghai AI Laboratory, Shanghai, China\\
\textsuperscript{*}Equal contribution\quad \textsuperscript{\textdagger}Corresponding author: \texttt{wangzhe@ecust.edu.cn}
}

\begin{document}
\maketitle

\begin{abstract}
Robotic manipulation in biomedical laboratories must accommodate changes in
object and equipment layouts while completing tasks within platform-defined
deadlines. Demonstration-trained policies often require task-specific
trajectories and fine-tuning to extend task coverage. Coding agents offer an
alternative by composing reusable robot modules into executable programs, but
iterative program synthesis and repeated test-time reasoning can incur
substantial inference costs. We present TempoPlan, a programmatic
task-planning framework that combines layout adaptation,
deadline-constrained execution, and cost-aware model allocation. A shared
module interface decouples RGB-D perception, motion control, and evaluation
from task- and simulator-specific implementations, with platform-specific
adapters enabling compatibility across heterogeneous simulation
environments. During development, a high-capability coding agent synthesizes
and refines task programs through simulation feedback. First-Success
Freezing fixes the program and its settings at the first episode that passes
the native task evaluator and visual checks, incurs no unresolved action errors, and
completes within the original task deadline. During held-out evaluation,
lower-cost agents execute the frozen program by selecting supported modules and grounding action targets and parameters from current observations. The
success-prioritized decision strategy prioritizes comparable verified successes and uses
failures to identify risks requiring additional checks. We evaluate
TempoPlan on 11 manipulation tasks across LabUtopia, AutoBio, and Pipette.
Across these tasks, GPT-6-luna (high) and DeepSeek4.1-Flash (high) achieve
macro-average success rates of 50.8\% and 72.0\%, respectively. By decoupling reusable task logic from simulator-specific
execution, TempoPlan provides a shared interface for task programming
across heterogeneous laboratory simulators, with platform adapters
connecting the interface to simulator-specific functionality. Separating
development from execution then lets inference resources be allocated
according to development and evaluation demands.
\par\medskip
\noindent\textbf{Project page:} \url{https://github.com/hbhuiyou/TempoPlan}
\end{abstract}

\section{Introduction}
\label{sec:introduction}

Laboratory automation has substantially improved the efficiency and
reproducibility of scientific experimentation, progressing from dedicated
automated instruments to integrated self-driving laboratories capable of
closed-loop experimentation \citep{tom2024selfdriving}. However, many laboratory automation systems
rely on predefined workflows, specialized hardware, and structured
operating environments, limiting their flexibility when experimental
tasks, equipment, or physical layouts change. Embodied intelligence offers
a promising route towards more generalizable laboratory robotics by
enabling robots to perceive their surroundings, reason about task
requirements, and adapt their actions through environmental feedback.
Recent advances in scientific simulation platforms, such as LabUtopia,
AutoBio, and Pipette \citep{li2025labutopia,lan2026autobio,liu2026pipette},
have further provided diverse experimental environments for
developing and evaluating these capabilities. A fundamental challenge is
therefore how to translate general-purpose embodied intelligence into
flexible and practically deployable laboratory manipulation.

\begin{figure*}[!t]
  \centering
  \includegraphics[width=\textwidth]{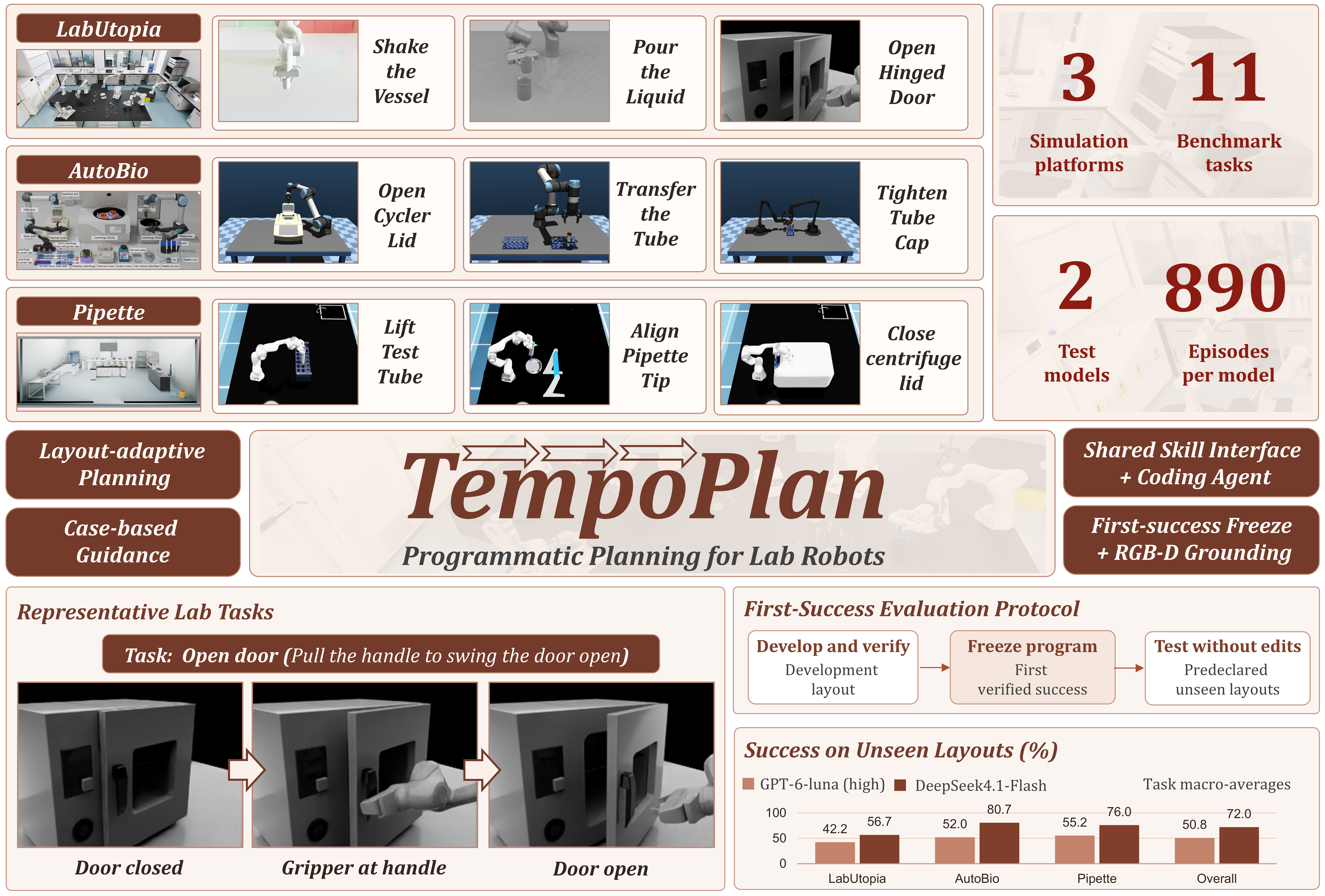}
  \caption{TempoPlan at a glance: laboratory platforms and tasks,
  the development-to-test workflow, and success rates on unseen layouts.
  Each agent runs 890 episodes across 11 tasks. Bars show task macro-averages.}
  \label{fig:tempoplan-overview}
\end{figure*}

Embodied intelligence has rapidly evolved from vision-language-action
(VLA) models to world-action models (WAMs), expanding robotic capabilities
through multimodal understanding and predictive modeling of physical
interactions \citep{zitkovich2023rt2,kim2025openvla,lu2026wams}. Despite their impressive generalization capabilities, these
approaches still rely on robot-specific training data, and adaptation to
specialized laboratory tasks can require additional data collection and
model fine-tuning \citep{kim2025openvla,ren2026labvla}. The emerging paradigm of robot-use agents (RUAs)
provides a new opportunity by leveraging the reasoning, coding, and
tool-use capabilities of general-purpose foundation models for robotic
control without task-specific training \citep{chu2026openrua}. Recent efforts, such as WetRobo
and OpenRUA, have demonstrated the potential of coding agents to
autonomously synthesize and execute robot control programs
\citep{oikawa2026wetrobo,chu2026openrua}. However,
repeated reasoning, code generation, and execution refinement can
introduce substantial latency and inference costs \citep{chun2026fcgraft,fu2026capx}. Moreover, programs
developed for individual task instances may lack the flexibility required
to accommodate new physical layouts. These challenges highlight the need
for a programmatic planning framework that supports reusable task
programs, adaptive execution, and efficient allocation of computational
resources.

To address these challenges, we present TempoPlan, a programmatic
task-planning framework with online scene adaptation for laboratory
robotics. Our contributions are summarized as follows.
\begin{itemize}
  \item \textbf{Cross-platform program synthesis.} TempoPlan integrates
  reusable robot modules through shared interfaces, enabling coding agents
  to synthesize and execute task programs across simulation platforms.
  \item \textbf{First-Success Freezing.} The framework establishes
  verified programs within platform-native deadlines and separates
  intensive development from repeated execution with lower-cost agents.
  \item \textbf{Online adaptation.} The agent computes action
  parameters from current RGB-D observations. Success-Prioritized Decisions
  with Failure-Guided Checks use past outcomes to select modules and
  verify risks.
\end{itemize}

This design supports layout-adaptive robotic manipulation
without task-specific data collection or model fine-tuning. As illustrated
in Figure~\ref{fig:tempoplan-overview}, we evaluate TempoPlan across three
laboratory simulation platforms, covering 11 manipulation tasks and 1,780
evaluation episodes.

\section{Related Work}
\label{sec:related-work}

\subsection{Code Generation for Robot Control}
\label{sec:related-code}

Robot code generation can support policy training or produce programs
for task execution.
ARPG uses a language-model agent to formulate a Markov decision process
and implement a simulator for policy training \citep{jegal2026arpg}.
Code as Policies and ProgPrompt express robot behaviors and plans as
programs that use available observations and skills
\citep{liang2023codeaspolicies,singh2023progprompt}. Within programmatic
control, CaP-X studies how skill abstraction and visual feedback
affect an agent's ability to compose and revise programs
\citep{fu2026capx}. FCGraft reuses validated functions and their
Transformer caches to improve the efficiency of policy synthesis
\citep{chun2026fcgraft}.
For laboratory manipulation, relocated objects require new target poses.
We reuse perception and control interfaces across platforms and ground
action parameters in current observations.

\subsection{Execution Feedback and Program Freezing}
\label{sec:related-feedback}

Execution feedback can inform program revision during development or
action selection during evaluation. During code generation,
\citet{ahn2025nesyro} combine symbolic verification with exploration
to gather missing observations while preserving task-relevant state.
CABTO uses planner feedback and environmental observations to refine
action models and control policies for behavior trees \citep{cai2026cabto}.

WetRobo uses feedback to adapt programs to laboratory equipment,
while ENPIRE combines environment
reset and verification to support iterative policy improvement
\citep{oikawa2026wetrobo,xiao2026enpire}. In systems that separate
development from deployment, the fixed component can vary. RACaP freezes
its policy APIs and uses visual feedback and experience memory to select
calls at runtime. ACE-CaP-0 freezes a task program selected after
development and runs it in repeated real-world trials
\citep{li2026racap,aceteam2026acecap}.

To evaluate how far the first verified task program generalizes, we
stop development when an episode first satisfies all success checks
within the original task deadline. Each test batch fixes the task
implementation and its designated agent. The agent can still choose modules and their parameters from current observations. When comparable cases are
available, verified successes guide module selection and relevant
failures identify risks to check.

\subsection{Benchmarks for Robot Manipulation}
\label{sec:related-benchmarks}

Robot manipulation benchmarks vary in their task coverage and evaluation
settings. Meta-World provides 50 simulated manipulation tasks for multi-task
and meta-reinforcement learning, while ManiSkill2 covers diverse object
models, robot configurations, and manipulation task families
\citep{yu2020metaworld,gu2023maniskill2}. With fixed
task instances and a shared robot interface, CodeActionBench compares
how often coding agents solve the same instances over multiple attempts
\citep{lyu2026codeactionbench}. With controlled scene perturbations,
RobotArena\(\infty\) measures how VLA policies respond to changes such
as object relocation \citep{jangir2026robotarena}. Repeating a trial
in the same scene tests consistency. Moving the receiving vessel
in a pouring task tests whether the robot can adjust where it pours
even when the initial grasp remains valid.

Laboratory benchmarks add task-specific demands. Chemistry3D supports
chemical robot interactions,
including liquid flow and transparent objects \citep{li2024chemistry3d}.
LabUtopia combines procedural scene generation with a five-level
benchmark ranging from individual actions to extended sequences of
mobile manipulation \citep{li2025labutopia}. AutoBio provides tasks
requiring precision in biology laboratories \citep{lan2026autobio}.
We study layout adaptation for the same laboratory task by running the
first verified program on predeclared unseen layouts excluded from development.
A common evaluation protocol pairs each task with its platform's
native evaluator.

\section{Methodology}
\label{sec:method}

\subsection{Problem Formulation and Overview}
\label{sec:method-overview}

We formulate layout-adaptive robot task planning as the synthesis and reuse
of executable task programs. Given a task goal \(g_\tau\), a library of
robot modules \(\mathcal{M}\), and a platform-defined task deadline
\(T_\tau\), the objective is to synthesize a program \(\pi\) that can
accomplish the same task across different environment layouts. The program
specifies reusable task logic, including module composition and execution
checks, while scene-dependent action decisions are determined online from
current observations.

\begin{figure*}[!t]
  \centering
  \includegraphics[width=\textwidth]{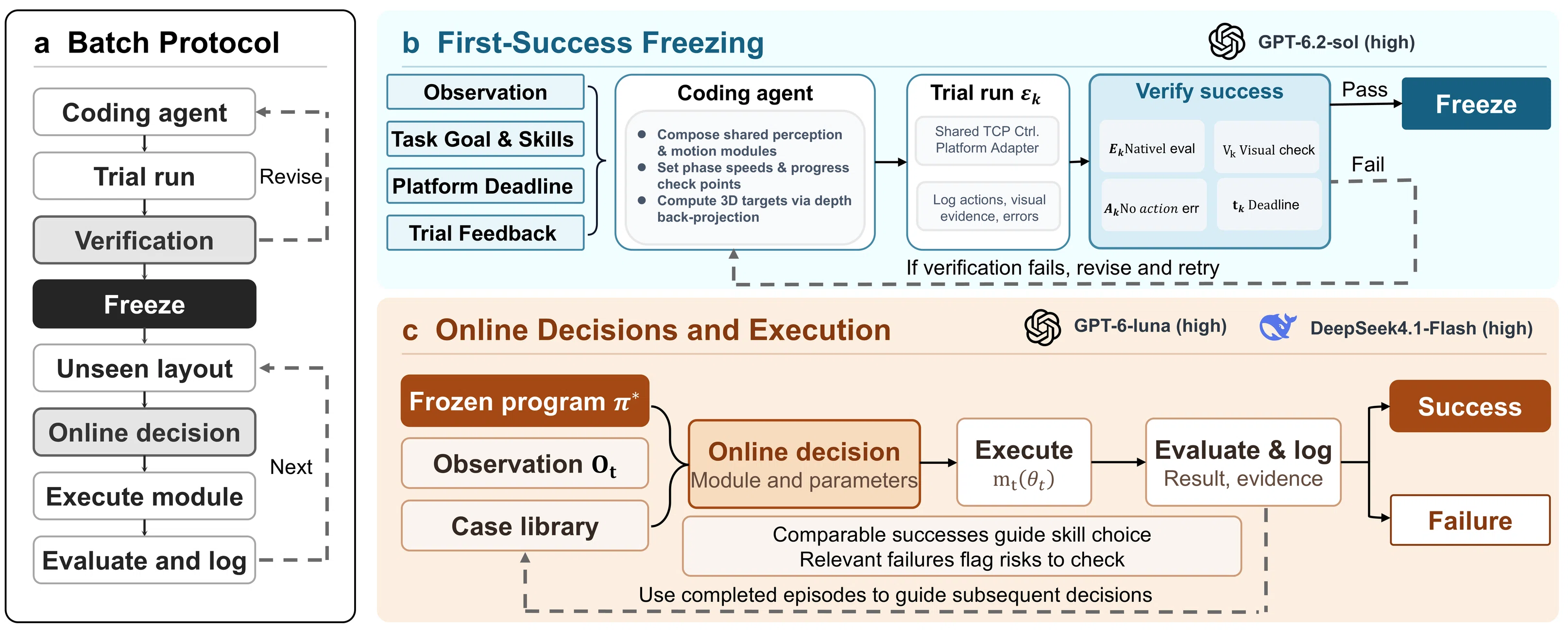}
  \caption{Development and evaluation workflow. The feedback loop to the
  case library applies to batches with rolling references.}
  \label{fig:coding-agent-framework}
\end{figure*}

TempoPlan separates program synthesis from repeated execution
(Figure~\ref{fig:coding-agent-framework}). A high-capability coding agent
revises a task program using simulation feedback until the first verified
success triggers freezing (panel b). Lower-cost agents then execute the
same program on unseen layouts. They select modules and compute action
parameters from current observations, using prior successes to guide
their choices and failures to identify risks to check (panel c).
This separation allows the robot to adapt to new layouts without
resynthesizing the program or training a task-specific policy.

\subsection{Reusable Task Programs and Cross-Platform Interfaces}
\label{sec:reusable-programs}

Laboratory tasks share operations such as object localization, arm motion,
and grasping. TempoPlan exposes these operations through a common module
interface. Platform adapters connect the interface to native cameras,
robot controllers, scene resets, task deadlines, and evaluators. We
develop a separate program for each benchmark task. Our experiments
evaluate reuse of the interface across simulators and reuse of each
program across layouts within its platform. They do not test direct
transfer of a program between simulators.

A task program specifies how to compose modules, when to check progress,
and which arguments to compute online. At step \(t\), the agent observes
\(o_t=(I_t,D_t,s_t)\), where \(I_t\) and \(D_t\) are RGB and depth images
and \(s_t\) is the measured robot state. It selects a module
\(m_t\in\mathcal{M}\) and arguments \(\theta_t\), such as a target pose or
waypoints. For example, when an object moves, the agent can reuse the
grasp module and back-project a newly selected image point into 3D using
depth and camera calibration. The native evaluator may use simulator
state for scoring. The agent has no access to object ground truth or
layout offsets when selecting actions.

The execution interface binds each motion plan to a current, single-use
measurement identifier and logs it with the actions. A recoverable
tracking, endpoint, or settling error during a tool center point (TCP)
move cancels the remaining commands in the plan. Recovery requires a
fresh observation so that the agent can recompute its target from the
state reached after the error. For example, if an approach stops short
of a handle, the agent must observe the new gripper pose before issuing
a corrected move. It cannot resume the remaining commands with the old
measurement identifier.

The program sets a nominal speed for each motion phase. In LabUtopia's
Open Door task, the robot approaches at \(0.22\,\mathrm{m/s}\) and
positions the gripper near the handle at \(0.095\,\mathrm{m/s}\).
The shared TCP controller synchronizes translation and rotation through
acceleration, cruise, and deceleration. It divides each tracking error
(position and orientation) by its respective tolerance and uses the
larger normalized error to adjust the phase rate. Either error can thus
slow both motions, which return smoothly toward the nominal rate as
tracking improves.

When the gripper is open and unloaded, a move can end as soon as the TCP
reaches a tight pose tolerance, leaving more time for subsequent actions.
For contact-sensitive moves or when holding an object, the controller
also requires acceptable endpoint errors, a stable TCP pose and gripper
opening, and low joint velocities over a measurement window. Visual
checks then assess whether the grasp or placement succeeded.

\subsection{First-Success Freezing}
\label{sec:first-success}

First-Success Freezing gives development an explicit stopping point.
A verified success establishes feasibility for the development agent
and layout used in that episode. Freezing before testing ensures that
the agent runs the same implementation on every held-out layout in a
batch. Revising the code after a test failure would make it difficult
to distinguish the effect of a layout change from that of a code change.

As shown in Figure~\ref{fig:coding-agent-framework}(b), the development
agent runs each candidate in simulation and revises it after a failed
trial. For development episode \(k\), let \(E_k\) indicate a pass on the
native evaluator, \(V_k\) a pass on the required visual checks with
recorded evidence, and \(A_k\) the absence of unresolved action errors.
With elapsed simulation time \(t_k\) and the original task deadline
\(T_\tau\), development stops at
\begin{equation}
  k^\star=\min\{k:E_kV_kA_k=1,\ t_k\leq T_\tau\}.
  \label{eq:first-success}
\end{equation}

Recovery and final verification count toward the same deadline. The
action log links each successful recovery to a fresh measurement.
We record the development agent and evidence for episode \(k^\star\)
and freeze the executable program \(\pi^\star\), prompts,
module-selection rules, and execution settings.

The development agent handles synthesis, debugging, and verification.
Each test batch fixes a designated execution agent and uses predeclared
layouts excluded from development. This allows different agents to run
the same implementation. They can still select modules, recompute
arguments, and perform permitted recovery within the original time
budget. The native evaluator determines scored success.

Freezing fixes the decision rules while leaving the action itself
dependent on the scene. For example, an approach
to a handle can use the same localization and motion modules on two
layouts but produce different waypoints. Replaying the original
waypoints would bind the program to the development layout.

\begin{figure*}[!t]
  \centering
  \includegraphics[width=\textwidth]{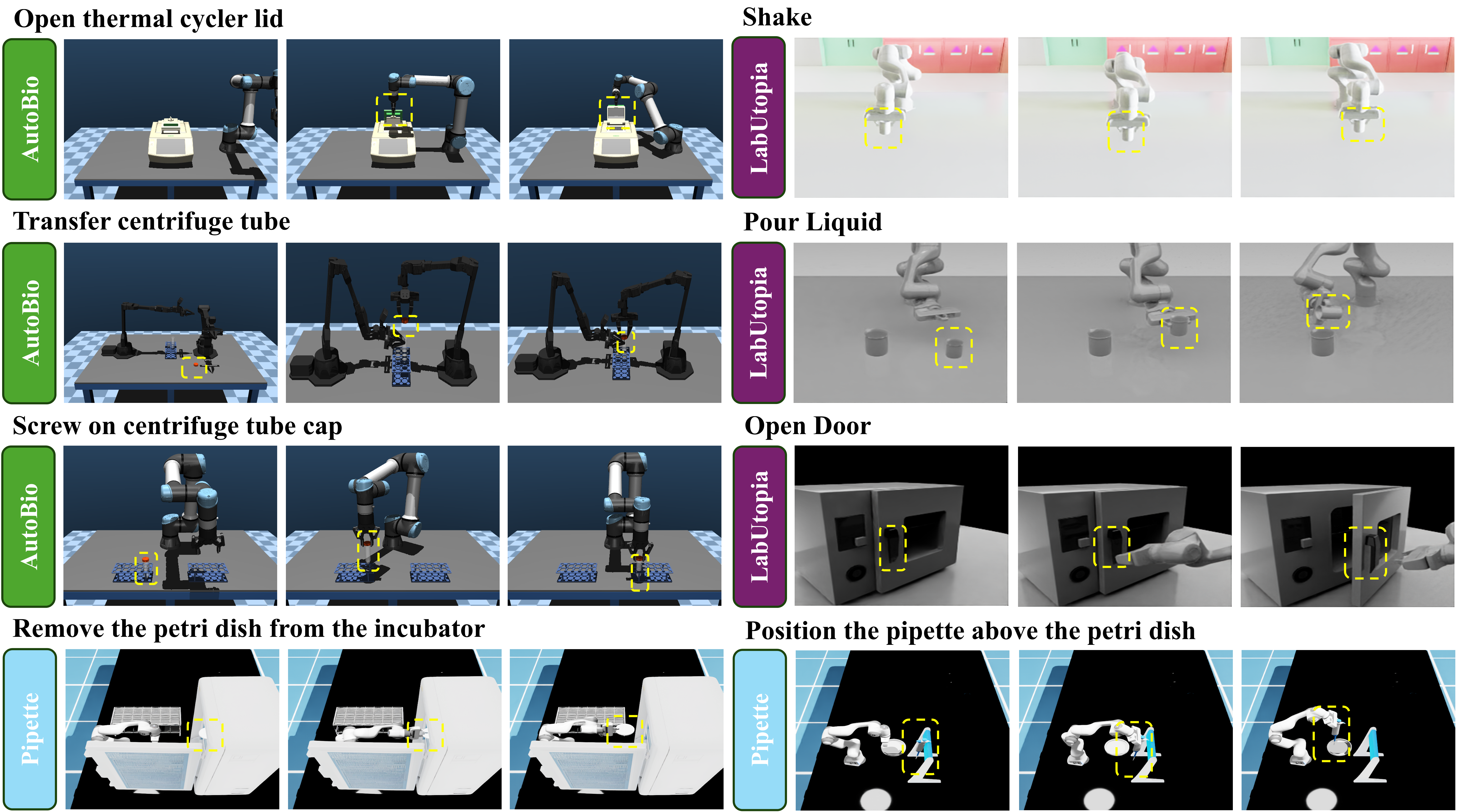}
  \caption{Eight representative manipulation tasks across AutoBio,
  LabUtopia, and Pipette. Each sequence shows three frames from left to
  right. Yellow dashed boxes mark objects or interaction regions.}
  \label{fig:task-executions}
\end{figure*}

\subsection{Success-Prioritized Decisions with Failure-Guided Checks}
\label{sec:case-guided-decisions}

At step \(t\), the execution agent uses the frozen program, current
observation, and admissible execution history \(\mathcal{H}_t\)
(Figure~\ref{fig:coding-agent-framework}(c)). We denote the agent's
choice of module and arguments by
\begin{equation}
  (m_t,\theta_t)=\mathcal{D}(\pi^\star,o_t,\mathcal{H}_t).
  \label{eq:online-decision}
\end{equation}

Here \(\mathcal{D}\) denotes the execution agent acting under the frozen
rules. Comparable successes verified by task evaluation and visual evidence
guide the choice of module sequence and reusable parameters. Relevant
failures identify assumptions to check, such as target depth, alignment,
or object stability after release. The agent can request another
observation or make an adjustment permitted by the frozen rules.

For example, in a vessel-shaking task, the agent can reuse a shaking
amplitude from comparable successful episodes once it has grasped the
vessel. It must locate the vessel and compute the grasp target from the
current RGB-D observation because the vessel may have moved.
If a prior attempt failed because the grasp was misaligned, the
relevant check is the gripper's alignment with the newly observed
vessel. The failed attempt supplies a reason to check the grasp, while
the current observation supplies the target.

We declare the admissible case library before each batch and keep
experiments separate. Each completed episode records its outcome and
supporting evidence. In batches with rolling references, only earlier
completed episodes from that same batch can augment the declared
library. Thus, a case from the first episode can inform the second,
but the first decision must use the initially declared library.
The program remains frozen. If comparable cases are unavailable,
the agent records which type of case is missing and relies on current
observations and program rules. Its decision log identifies the cases consulted, risks checked,
and observations supporting the action.

\section{Experiments}

Our experiments investigate whether TempoPlan can reuse executable task
programs across unseen layouts, how separating program development from
execution affects computational resource allocation, and which factors
influence the reliability of adaptive execution.

\subsection{Experimental Setup}
\label{sec:experimental-setup}

\paragraph{Platforms and tasks.}
We evaluate 11 manipulation tasks across three laboratory simulators
(Figure~\ref{fig:task-executions}). LabUtopia contributes one task from
each of three difficulty levels using a Franka Panda in Isaac Sim 5.1.
AutoBio contributes three tasks using UR5e and dual-arm ALOHA VX300s
configurations in MuJoCo 3.3.0. Pipette provides five tasks across three
categories using a Franka Panda in Isaac Lab 2.3.2 with Isaac Sim 5.1.
All experiments run on Ubuntu 24.04 with an NVIDIA RTX 4090 GPU.

\paragraph{Development and test agents.}
GPT-6.2-sol (high) synthesizes, debugs, and verifies each task program.
GPT-6-luna (high) and DeepSeek4.1-Flash (high) independently execute
the same frozen programs on the same held-out layouts. Both select
modules and compute scene-dependent arguments from current RGB-D images
and robot state.

\paragraph{Development and evaluation protocol.}
We freeze each program at its first verified development success
(Figure~\ref{fig:coding-agent-framework}). The agent performs visual
self-review, and the native evaluator scores each test episode.
Actions and retries share the original simulation-time budget. Reference
cases follow the scope declared for each batch. All tests use the prompt
\emph{Follow AGENTS.md and run formal tests for [task] on [test layouts]
in [experiment directory]. Report the results using the project protocol.}

\begin{table*}[!t]

\centering
\small
\begin{tabular}{@{}p{0.30\textwidth}@{}w{c}{0.15\textwidth}@{}w{c}{0.21\textwidth}@{}*{2}{w{c}{0.17\textwidth}@{}}}
\toprule
\textbf{LabUtopia} & \multicolumn{2}{c}{\textbf{TempoPlan}} &
\multicolumn{2}{c}{\textbf{Platform baselines}} \\
\cmidrule(lr){2-3}\cmidrule(l){4-5}
Task & GPT-6-luna (high) & DeepSeek4.1-Flash (high) & ACT & DP \\
\midrule
Shake       &  80.0 & \textbf{93.3} & \textbf{93.3}        & 86.7        \\
Pour Liquid &  26.7 & 46.7 & \textbf{67.5}        & 50.0        \\
Open Door   &  20.0 & 30.0 & \textbf{73.3}        & 63.3        \\
\bottomrule
\end{tabular}

\smallskip
\begin{tabular}{@{}p{0.30\textwidth}@{}w{c}{0.15\textwidth}@{}w{c}{0.21\textwidth}@{}*{2}{w{c}{0.17\textwidth}@{}}}
\toprule
\textbf{AutoBio} & \multicolumn{2}{c}{\textbf{TempoPlan}} &
\multicolumn{2}{c}{\textbf{Platform baselines}} \\
\cmidrule(lr){2-3}\cmidrule(l){4-5}
Task & GPT-6-luna (high) & DeepSeek4.1-Flash (high) & \(\pi_0\) & RDT \\
\midrule
Open thermal cycler lid      & 94.0 & 95.0 & 96.0 & \textbf{99.0} \\
Transfer centrifuge tube     & 62.0 & \textbf{98.0} & 40.7 &  2.0 \\
Screw on tube cap (dual-arm) &  0.0 & \textbf{49.0} &  2.0 &  8.3 \\
\bottomrule
\end{tabular}

\smallskip
\begin{tabular}{@{}p{0.30\textwidth}@{}w{c}{0.15\textwidth}@{}w{c}{0.21\textwidth}@{}*{3}{w{c}{0.1133\textwidth}@{}}}
\toprule
\textbf{Pipette} & \multicolumn{2}{c}{\textbf{TempoPlan}} &
\multicolumn{3}{c}{\textbf{Platform baselines}} \\
\cmidrule(lr){2-3}\cmidrule(l){4-6}
Task & GPT-6-luna (high) & DeepSeek4.1-Flash (high) & ACT & SmolVLA & \(\pi_0\) \\
\midrule
Pick up test tube                 & 46.0 & \textbf{98.0} & 13.0 & 24.0 &  5.0 \\
Position pipette above Petri dish & 5.0 & 11.0 & \textbf{40.0} & 35.0 & 10.0 \\
Remove Petri dish from incubator  & 91.0 & \textbf{94.0} & 30.0 & 26.3 &  4.0 \\
Close centrifuge lid              & 95.0 & 88.0 & 77.7 & \textbf{96.7} & 35.3 \\
Place centrifuge tube on balance  & 39.0 & \textbf{89.0} &  2.0 & 13.3 &  0.7 \\
\bottomrule
\end{tabular}

\smallskip
\parbox{\textwidth}{\footnotesize\raggedright
Baselines are quoted from their source work as reference comparisons. All
are trained on task-specific demonstrations (AutoBio: 100 per task;
Pipette: augmented demos); AutoBio and Pipette use 100 evaluation
episodes per task, averaged over three runs (AutoBio) or three seeds
(Pipette). TempoPlan uses no task-specific training data and runs 100
test episodes per task on AutoBio and Pipette and 30 per task on LabUtopia.
The LabUtopia baseline episode count is unreported.
DP: Diffusion Policy; $\pi_0$: vision-language-action flow model \citep{black2025pi0}.}\par
\normalsize
\caption{Task-level success rates (\%) of coding agents and simulation
platform baselines.}
\label{tab:task-success}
\end{table*}

\paragraph{Layouts, metrics, and baselines.}
Each agent runs 30 episodes per LabUtopia task and 100 per AutoBio and
Pipette task, totaling 890. LabUtopia derives layout seeds from master
seed 42, Pipette samples layouts with seed 0, and AutoBio uses one layout
per seed in the range 200--299. We exclude all test layouts from development.
Task success rate is the fraction of scored episodes that succeed.
One success changes the rate by about 3.3 percentage points on LabUtopia
and one point on AutoBio and Pipette. The macro-average weights all 11 tasks equally despite their different
episode counts. Published demonstration-trained policies are included
as reference baselines under their original evaluation settings
(Table~\ref{tab:task-success}).

\subsection{Program Reuse across Unseen Layouts}
\label{sec:success-rates}

With no task-specific training or test-time program revision, GPT-6-luna
(high) and DeepSeek4.1-Flash (high) achieve macro-average success rates
of 50.8\% and 72.0\%, respectively (Table~\ref{tab:task-success}).
DeepSeek leads on ten of the 11 tasks. Its largest margins are 52
percentage points on test-tube pickup, 50 on tube placement on the
balance, and 49 on dual-arm cap tightening. GPT-6-luna leads on
centrifuge lid closing (95.0\% versus 88.0\%).

\paragraph{LabUtopia.}
Both agents succeed most often on Shake (80.0\% and 93.3\%,
respectively), where DeepSeek matches ACT at the reported precision.
Both fall below the published baselines on Pour Liquid (26.7\% and
46.7\%) and Open Door (20.0\% and 30.0\%). After a grasp, shaking can
reuse a fixed amplitude. Pouring requires positioning one vessel
relative to another, and opening a door requires maintaining contact
with a moving handle.

\paragraph{AutoBio.}
The two agents perform similarly on thermal cycler lid opening
(94.0\% and 95.0\%). On centrifuge tube transfer, GPT-6-luna achieves
62.0\% and DeepSeek 98.0\%, compared with 40.7\% for the strongest
reported baseline. On dual-arm cap tightening, the same frozen program
produces zero successes with GPT-6-luna and 49 with DeepSeek on the
100 paired layouts.

\paragraph{Pipette.}
DeepSeek achieves 98.0\% on test-tube pickup, 94.0\% on Petri dish
removal, and 89.0\% on tube placement on the balance. Both agents have
difficulty positioning the pipette above a Petri dish (5.0\% and
11.0\%, compared with 40.0\% for ACT). Thus, a program that passed
development can still fail on most unseen layouts with either agent.

The paired layouts let us compare agents while holding the task
implementation and test instances fixed. On test-tube pickup, for
example, GPT-6-luna succeeds in 46 of 100 episodes and DeepSeek in 98.
On pipette positioning, switching agents changes the count by only six.
The size of the gap therefore depends on the task, even within one
platform.

\begin{table*}[!t]

\begin{tabular}{@{}p{0.11\textwidth}@{\hspace{2pt}}p{0.27\textwidth}@{}w{c}{0.10\textwidth}@{}w{c}{0.14\textwidth}@{\hspace{2pt}}w{c}{0.16\textwidth}@{\hspace{2pt}}w{c}{0.20\textwidth}@{}}
\toprule
\multirow{2}{*}[\dimexpr0pt-(\aboverulesep+\cmidrulewidth+\belowrulesep)/2\relax]{Platform} &
\multirow{2}{*}[\dimexpr0pt-(\aboverulesep+\cmidrulewidth+\belowrulesep)/2\relax]{Task} &
\multicolumn{2}{c}{\textbf{Development}} & \multicolumn{2}{c}{\textbf{Total test time}} \\
\cmidrule(lr){3-4}\cmidrule(l){5-6}
 & & Rounds & Time & GPT-6-luna (high) & DeepSeek4.1-Flash (high) \\
\midrule
\multirow{3}{*}{LabUtopia} & Shake   &  7 & 21\,min           & 1\,h 28\,min       & 55\,min 27\,s \\
          & Pour Liquid             & 11 & 20\,min           & 2\,h 8\,min        & 1\,h 45\,min 59\,s \\
          & Open Door               & 10 & 14\,min 56\,s     & 2\,h 12\,min       & 1\,h 05\,min \\
\midrule
\multirow{3}{*}{AutoBio} & Open thermal cycler lid & 11 & 5\,h 43\,min      & 6\,h 27\,min       & 5\,h 00\,min \\
          & Transfer centrifuge tube          &  2 & 7\,min 50\,s      & 6\,h 26\,min       & 5\,h 31\,min \\
          & Screw on tube cap (dual-arm)      &  4 & 39\,min 36\,s     & 7\,h 43\,min       & 8\,h 35\,min \\
\midrule
\multirow{5}{*}{Pipette} & Pick up test tube    &  1 & 2\,min 03\,s      & 2\,h 34\,min & 1\,h 59\,min \\
          & Position pipette above Petri dish &  1 & 2\,min 23\,s      & 3\,h 31\,min & 1\,h 36\,min \\
          & Remove Petri dish from incubator  &  4 & 13\,min 23\,s     & 4\,h 56\,min & 2\,h 35\,min \\
          & Close centrifuge lid              &  1 & 3\,min 28\,s      & 2\,h 45\,min & 3\,h 53\,min \\
          & Place centrifuge tube on balance  &  2 & 4\,min 01\,s      & 3\,h 00\,min & 2\,h 56\,min \\
\bottomrule
\end{tabular}
\normalsize
\caption{Development rounds and elapsed time for development and testing.}
\label{tab:task-timing}
\end{table*}

\begin{table*}[!t]

\centering
\small
\setlength{\tabcolsep}{2.5pt}
\begin{tabular*}{\textwidth}{@{\extracolsep{\fill}}ll*{8}{c}@{}}
\toprule
Platform & Task & Success & Failure & 1st half & 2nd half & No contact & No IK solution & After contact & Other \\
\midrule
\multicolumn{10}{@{}l}{\textbf{GPT-6-luna (high)}} \\
\multirow{3}{*}{LabUtopia} & Shake &  24 &   6 &  10 &  14 &   5 &   0 &   1 &   0 \\
          & Pour Liquid &   8 &  22 &   5 &   3 &  13 &   6 &   1 &   2 \\
          & Open Door &   6 &  24 &   4 &   2 &   1 &   5 &   7 &  11 \\
\midrule
\multirow{3}{*}{AutoBio} & Open thermal cycler lid &  94 &   6 &  45 &  49 &   0 &   0 &   2 &   4 \\
          & Transfer centrifuge tube &  62 &  38 &  13 &  49 &   1 &   0 &  37 &   0 \\
          & Screw on tube cap (dual-arm) &   0 & 100 &   0 &   0 &   3 &   0 &  61 &  36 \\
\midrule
\multirow{5}{*}{Pipette} & Pick up test tube &  46 &  54 &  16 &  30 &  12 &   0 &  38 &   4 \\
          & Position pipette above Petri dish &   5 &  95 &   0 &   5 &  79 &   0 &  11 &   5 \\
          & Remove Petri dish from incubator &  91 &   9 &  46 &  45 &   2 &   0 &   7 &   0 \\
          & Close centrifuge lid &  95 &   5 &  48 &  47 &   0 &   0 &   3 &   2 \\
          & Place centrifuge tube on balance &  39 &  61 &  11 &  28 &  41 &   0 &  17 &   3 \\
\midrule
\multicolumn{10}{@{}l}{\textbf{DeepSeek4.1-Flash (high)}} \\
\multirow{3}{*}{LabUtopia} & Shake &  28 &   2 &  13 &  15 &   1 &   0 &   1 &   0 \\
          & Pour Liquid &  14 &  16 &   5 &   9 &   2 &   6 &   8 &   0 \\
          & Open Door &   9 &  21 &   5 &   4 &   0 &   5 &  11 &   5 \\
\midrule
\multirow{3}{*}{AutoBio} & Open thermal cycler lid &  95 &   5 &  47 &  48 &   0 &   0 &   5 &   0 \\
          & Transfer centrifuge tube &  98 &   2 &  49 &  49 &   1 &   0 &   1 &   0 \\
          & Screw on tube cap (dual-arm) &  49 &  51 &  22 &  27 &   2 &   2 &  29 &  18 \\
\midrule
\multirow{5}{*}{Pipette} & Pick up test tube &  98 &   2 &  48 &  50 &   1 &   0 &   1 &   0 \\
          & Position pipette above Petri dish &  11 &  89 &   5 &   6 &  43 &   0 &   3 &  43 \\
          & Remove Petri dish from incubator &  94 &   6 &  47 &  47 &   1 &   0 &   1 &   4 \\
          & Close centrifuge lid &  88 &  12 &  43 &  45 &   0 &   0 &  11 &   1 \\
          & Place centrifuge tube on balance &  89 &  11 &  45 &  44 &   0 &   0 &   4 &   7 \\
\bottomrule
\end{tabular*}

\smallskip
\parbox{\textwidth}{\footnotesize\raggedright
Half columns count successes. Other is the residual failure category.}
\normalsize
\caption{Success counts and failure attribution for GPT-6-luna (high) and DeepSeek4.1-Flash (high) across the three platforms.}
\label{tab:failure-attribution}
\end{table*}

\subsection{Development Effort and Execution Time}
\label{sec:development-cost}

Development takes 54 rounds and approximately 7\,h 52\,min across the
11 tasks (Table~\ref{tab:task-timing}). Pouring and thermal cycler lid
opening each take 11 rounds. The latter accounts for 5\,h 43\,min,
including development of the shared AutoBio adapter subsequently used
for the other two tasks. The round count alone
therefore gives an incomplete picture of development effort. Pouring
takes the same number of rounds as lid opening but only 20\,min.
The recorded time for lid opening combines platform integration and
task programming, so it cannot be assigned entirely to the task.

Three programs pass verification in one round. Among them, pipette
positioning takes 2\,min 23\,s and succeeds on only 5.0\% and 11.0\% of
test layouts, whereas centrifuge lid closing succeeds on 95.0\% and
88.0\%. Tube transfer takes two rounds (7\,min 50\,s) and reaches
62.0\% and 98.0\%. These observations illustrate that initial program
feasibility and subsequent layout adaptability represent distinct
properties of programmatic task planning.

Freezing spreads the initial synthesis effort over repeated executions
and allows a different agent to run the program without further
debugging. Over 890 episodes per agent, total wall-clock time is
43.2\,h for GPT-6-luna and 35.9\,h for DeepSeek. DeepSeek completes
nine of the 11 batches in less time, including Open Door (1\,h 05\,min
versus 2\,h 12\,min). The two exceptions differ in outcome. On dual-arm
cap tightening, DeepSeek takes 52\,min longer and records 49 more
successes. On centrifuge lid closing, it takes 68\,min longer
(3\,h 53\,min versus 2\,h 45\,min) and records seven fewer successes.
Execution times vary across tasks, reflecting differences in interaction
complexity and agent behavior. The platform enforces each task deadline
in simulation time. The wall-clock totals cover complete test runs and
do not isolate model inference costs.

\subsection{Execution Dynamics and Failure Analysis}
\label{sec:failure-attribution}

\paragraph{Batch halves.}
Table~\ref{tab:failure-attribution} reports successes in the first and
second halves of each batch. GPT-6-luna records 19 and 19 on LabUtopia,
58 and 98 on AutoBio, and 121 and 155 on Pipette. Tube transfer accounts
for 36 of the 40 additional AutoBio successes, rising from 13 to 49 out
of 50 episodes per half. DeepSeek records 23 and 28, 118 and 124, and
188 and 192 on the respective platforms.

These observations are consistent with the potential value of accumulating
execution experience without modifying task programs. However, the two
batch halves contain different layouts, and their performance differences
cannot be attributed exclusively to case-guided decisions.

The aggregate counts can also conceal changes in opposite directions.
On LabUtopia, GPT-6-luna records four more successes on Shake in the
second half, offset by two fewer on each of Pour Liquid and Open Door.
On AutoBio, DeepSeek succeeds on 49 of 50 tube transfers in each half,
leaving room for at most one additional success.

On Pipette, two tasks account for 31 of the 34 additional GPT-6-luna
successes. Test-tube pickup rises from 16 to 30 successes and tube
placement on the balance from 11 to 28. Pipette positioning gains
five successes, while Petri dish removal and centrifuge lid closing
each lose one. DeepSeek already succeeds on 48 pickups and 45
placements in the first half. We use the full batch for all task
success rates.

\paragraph{Failure attribution.}
To identify the factors limiting program reuse, we categorize failed
episodes according to their execution records: No contact, No IK solution,
After contact, and Other. These categories distinguish failures in
establishing physical interaction, geometric feasibility, subsequent
manipulation, and remaining execution conditions, including deadline
expirations.

For GPT-6-luna, the two pre-contact categories together account for
86.4\% of failures on Pour Liquid and 83.2\% on pipette positioning.
After-contact failures dominate tube transfer (97.4\%) and dual-arm cap
tightening (61.0\%). For DeepSeek, 29 of 51 failures on cap
tightening occur after contact, while pipette positioning remains limited
by pre-contact and other execution failures.

On Pour Liquid, each agent encounters six inverse-kinematics
failures. The two agents differ most in how often they fail to
establish contact with the source vessel. GPT-6-luna records 13
such failures and DeepSeek only two. The pattern reverses after
contact, with one failure for GPT-6-luna and eight for DeepSeek.
Once the agent has grasped the source vessel, it still needs to
align the two vessels and control the tilt during pouring.

Open Door illustrates why the failure stage matters. GPT-6-luna has
five inverse-kinematics failures and seven after-contact failures among 24 failures. DeepSeek
also has five inverse-kinematics failures, but 11 of its 21 failures
occur after contact. An approach check alone would leave failures
after contact unaddressed.

On AutoBio, DeepSeek completes 36 more tube transfers than
GPT-6-luna. The entire gap lies in the after-contact counts, with
37 failures for GPT-6-luna and one for DeepSeek. Each agent also
fails once to establish contact. Cap tightening poses a further
coordination problem. One arm must hold the tube steady while the
other aligns and rotates the cap. Checking the relative pose of
the cap and tube during rotation could reveal a loss of alignment.

On Pipette, two tasks with similar gaps in success rate point to
different checks. On test-tube pickup, the largest difference occurs
after contact, with 38 failures for GPT-6-luna and one for DeepSeek.
On balance placement, GPT-6-luna records 41 no-contact failures
and DeepSeek records none. Together, placement and
pipette positioning account for 120 of the 134 GPT-6-luna failures
without contact on this platform. A useful diagnostic for pickup is
whether the tube moves with the gripper during the initial lift.
For placement, the first question is whether the gripper reaches the
tube at its observed location.

These patterns motivate reachability and alignment checks before
contact and checks for grasp retention and object stability afterward.
Any correction must use the frozen program's modules and fit within
the remaining time.

\section{Conclusion and Future Work}
\label{sec:conclusion}

We presented TempoPlan, a programmatic task-planning framework for laboratory
robots that adapts execution to changing layouts. Shared cross-platform module
interfaces and platform adapters separate task logic from simulator-specific
execution.
First-Success Freezing establishes a development stopping point and
holds the implementation fixed during evaluation, while online decisions use
current observations and available success and failure evidence to select
modules and check risks. Across 11 simulated tasks, GPT-6-luna (high) and
DeepSeek4.1-Flash (high) achieved task macro-average success rates of 50.8\%
and 72.0\%, respectively. The frozen programs execute on unseen layouts,
with success varying across tasks and agents. On LabUtopia, DeepSeek
leads on all three tasks, and both agents succeed most often on Shake.

\paragraph{Physical feasibility and recovery.}
Symbolic checks and interaction feedback help validate generated robot code
\citep{ahn2025nesyro,cai2026cabto}. An open problem is what evidence suffices
to predict a feasible approach and detect loss of contact during execution.
We will test pre-contact reachability and grasp checks, and use visual and
force feedback to detect slip and select recovery actions within the
original task deadline.

\paragraph{Transfer to real robots.}
Skill abstraction, procedure adaptation, and verified code reuse can improve
performance \citep{fu2026capx,kim2026nesycr,chun2026fcgraft}. Future work
will transfer TempoPlan to real laboratory robots and evaluate its program
reuse, observation-driven adaptation, and experience-guided decisions under
physical sensing and execution conditions.

\paragraph{Evidence for freezing under a fixed budget.}
Repeated adaptation and verification can improve robot programs
\citep{oikawa2026wetrobo,xiao2026enpire}, leaving open how much evidence
is needed before deployment. We will compare First-Success Freezing with
freezing after validation on predeclared development perturbations, under
matched simulation and inference budgets. Independent tests on unseen
layouts and ablations of case guidance and recovery will measure their
effects on success, failure stage, and execution cost.

\bibliography{references}

@inproceedings{fu2026capx,
  title     = {{CaP-X}: A Framework for Benchmarking and Improving Coding Agents for Robot Manipulation},
  author    = {Fu, Letian and Yu, Justin and El-Refai, Karim and Kou, Ethan and Xue, Haoru and Huang, Huang and Xiao, Wenli and Fei-Fei, Li and Shi, Guanya and Wu, Jiajun and Sastry, S. Shankar and Zhu, Yuke and Goldberg, Ken and Fan, Linxi},
  booktitle = {Proceedings of the 43rd International Conference on Machine Learning},
  series    = {Proceedings of Machine Learning Research},
  volume    = {306},
  pages     = {32155--32212},
  year      = {2026}
}

@misc{xiao2026enpire,
  title        = {{ENPIRE}: Agentic Robot Policy Self-Improvement in the Real World},
  author       = {Xiao, Wenli and Xie, Jia and Zhang, Tonghe and Lin, Haotian and Fu, Letian and Xue, Haoru and Lu, Jalen and Yang, Yi and Dai, Cunxi and Wang, Zi and Wu, Jimmy and Wang, Guanzhi and Sastry, S. Shankar and Goldberg, Ken and Fan, Linxi and Zhu, Yuke and Shi, Guanya},
  year         = {2026},
  howpublished = {arXiv:2606.19980},
  note         = {Accepted at the Conference on Robot Learning (CoRL 2026)}
}

@misc{oikawa2026wetrobo,
  title        = {{WetRobo}: A Reproducible Robot Kit for Coding Agents in Biological Laboratories},
  author       = {Oikawa, Yuna and Endo, Kei and Uzawa, Takanori and Zhang, Yunzhe and Anjaria, Manan and Pinto, Lerrel and Yang, Sherry and Tsuda, Koji},
  year         = {2026},
  howpublished = {arXiv:2609.18435}
}

@inproceedings{li2025labutopia,
  title     = {{LabUtopia}: High-Fidelity Simulation and Hierarchical Benchmark for Scientific Embodied Agents},
  author    = {Li, Rui and Hu, Zixuan and Qu, Wenxi and Zhang, Jinouwen and Yin, Zhenfei and Zhang, Sha and Huang, Xuantuo and Wang, Hanqing and Wang, Tai and Pang, Jiangmiao and Ouyang, Wanli and Bai, Lei and Zuo, Wangmeng and Duan, Ling-Yu and Zhou, Dongzhan and Tang, Shixiang},
  booktitle = {Advances in Neural Information Processing Systems},
  volume    = {38},
  year      = {2025}
}

@inproceedings{lan2026autobio,
  title     = {{AutoBio}: A Simulation and Benchmark for Robotic Automation in Digital Biology Laboratory},
  author    = {Lan, Zhiqian and Jiang, Yuxuan and Wang, Ruiqi and Xie, Xuanbing and Zhang, Rongkui and Zhu, Yicheng and Li, Peihang and Yang, Tianshuo and Chen, Tianxing and Gao, Haoyu and Yang, Xiaokang and Li, Xuelong and Zhang, Hongyuan and Mu, Yao and Luo, Ping},
  booktitle = {International Conference on Learning Representations},
  year      = {2026}
}

@inproceedings{kim2025openvla,
  title     = {{OpenVLA}: An Open-Source Vision-Language-Action Model},
  author    = {Kim, Moo Jin and Pertsch, Karl and Karamcheti, Siddharth and Xiao, Ted and Balakrishna, Ashwin and Nair, Suraj and Rafailov, Rafael and Foster, Ethan P. and Sanketi, Pannag R. and Vuong, Quan and Kollar, Thomas and Burchfiel, Benjamin and Tedrake, Russ and Sadigh, Dorsa and Levine, Sergey and Liang, Percy and Finn, Chelsea},
  booktitle = {Proceedings of the 8th Conference on Robot Learning},
  series    = {Proceedings of Machine Learning Research},
  volume    = {270},
  pages     = {2679--2713},
  year      = {2025}
}

@misc{ren2026labvla,
  title        = {{LabVLA}: Grounding Vision-Language-Action Models in Scientific Laboratories},
  author       = {Ren, Baochang and Liu, Xinjie and Chen, Xi and Liu, Yanshuo and Li, Chenxi and Gao, Daqi and Su, Zeqin and Xing, Jintao and Xue, Zirui and Li, Rui and Zhao, Xiangyu and Qiao, Shuofei and Pan, Minting and Zuo, Wangmeng and Bai, Lei and Zhou, Dongzhan and Zhang, Ningyu and Chen, Huajun},
  year         = {2026},
  howpublished = {arXiv:2606.13578}
}

@inproceedings{liang2023codeaspolicies,
  title     = {Code as Policies: Language Model Programs for Embodied Control},
  author    = {Liang, Jacky and Huang, Wenlong and Xia, Fei and Xu, Peng and Hausman, Karol and Ichter, Brian and Florence, Pete and Zeng, Andy},
  booktitle = {IEEE International Conference on Robotics and Automation},
  pages     = {9493--9500},
  year      = {2023},
  doi       = {10.1109/ICRA48891.2023.10160591}
}

@inproceedings{singh2023progprompt,
  title     = {{ProgPrompt}: Generating Situated Robot Task Plans Using Large Language Models},
  author    = {Singh, Ishika and Blukis, Valts and Mousavian, Arsalan and Goyal, Ankit and Xu, Danfei and Tremblay, Jonathan and Fox, Dieter and Thomason, Jesse and Garg, Animesh},
  booktitle = {IEEE International Conference on Robotics and Automation},
  pages     = {11523--11530},
  year      = {2023},
  doi       = {10.1109/ICRA48891.2023.10161317}
}

@misc{lyu2026codeactionbench,
  title        = {{CodeActionBench}: Evaluating Agentic Code-as-Policy for Embodied Manipulation},
  author       = {Lyu, Yiheng and Jiang, Xueying and Li, Wenhao and Lu, Shijian and Zhang, Gongjie},
  year         = {2026},
  howpublished = {arXiv:2609.33807}
}

@inproceedings{chun2026fcgraft,
  title     = {Functional Cache Grafting: Robust and Rapid Code-Policy Synthesis for Embodied Agents},
  author    = {Chun, Saehun and Choi, Wonje and Choi, Sera and Ahn, Sanghyun and Woo, Honguk},
  booktitle = {Proceedings of the 43rd International Conference on Machine Learning},
  series    = {Proceedings of Machine Learning Research},
  volume    = {306},
  pages     = {20799--20839},
  year      = {2026}
}

@inproceedings{ahn2025nesyro,
  title     = {Towards Reliable Code-as-Policies: A Neuro-Symbolic Framework for Embodied Task Planning},
  author    = {Ahn, Sanghyun and Choi, Wonje and Lee, Junyong and Park, Jinwoo and Woo, Honguk},
  booktitle = {Advances in Neural Information Processing Systems},
  volume    = {38},
  year      = {2025},
  doi       = {10.52202/085713-2533}
}

@inproceedings{cai2026cabto,
  title     = {{CABTO}: Context-Aware Behavior Tree Grounding for Robot Manipulation},
  author    = {Cai, Yishuai and Chen, Xinglin and Mao, Yunxin and Hu, Kun and Li, Minglong},
  booktitle = {Proceedings of the AAAI Conference on Artificial Intelligence},
  volume    = {40},
  pages     = {36180--36188},
  year      = {2026},
  doi       = {10.1609/aaai.v40i43.40936}
}

@inproceedings{kim2026nesycr,
  title     = {Cross-Domain Demo-to-Code via Neurosymbolic Counterfactual Reasoning},
  author    = {Kim, Jooyoung and Choi, Wonje and Song, Younguk and Woo, Honguk},
  booktitle = {Proceedings of the IEEE/CVF Conference on Computer Vision and Pattern Recognition},
  pages     = {18848--18858},
  year      = {2026}
}

@inproceedings{jegal2026arpg,
  title     = {{LLMs} as {MDP} Designers: A Dependency-Aware Agentic Framework for Automated Robot Policy Generation},
  author    = {Je-Gal, Hong and Kim, Jinwoo and Yi, Chanbin and Lee, Hyun-Suk},
  booktitle = {Annual Conference on Neural Information Processing Systems},
  year      = {2026},
  note      = {Accepted manuscript, arXiv:2611.04974}
}

@misc{li2026racap,
  title        = {{RACaP}: Agentic Reasoning, Acting, and Coding as Policies for Evolvable Robot Learning},
  author       = {Li, Zexi and Zhang, Yehang and Huang, Haojian and Zhou, Bohan and Li, Wenqian and Wang, Chenxu and Chang, Yifan and Wei, Yangkai and Zhang, Tianyi and Chen, Ying-Cong and Zhou, Kaiwen and Li, Yinchuan and Cheng, James},
  year         = {2026},
  howpublished = {arXiv:2609.29394}
}

@misc{aceteam2026acecap,
  title        = {{ACE-CaP-0}: Real-World Code-as-Policies in the Era of Experience},
  author       = {{ACE-CaP Team} and Wei, Changxu and Qing, Yunpeng and Ma, Guozheng and Liu, Bowen and He, Zexin and Kong, Yilun and Gu, Haoming and Liu, Jingyuan and Zhu, Tianyu and Wang, Jianfei and Kou, Junqiang and Mo, Huinan and Lv, Hao and Li, Pengbin and Wang, Yuesong and Li, Bo and Zhou, Huan and Liu, Shunyu and Liu, Chunxiao and Jin, Bixuan and Yin, Shaopeng and Wang, Fei and Hou, Zhi and Huang, Jiaxing and Zou, Changqing and Tao, Dacheng and Wang, Xiaogang},
  year         = {2026},
  howpublished = {arXiv:2611.16872}
}

@inproceedings{jangir2026robotarena,
  title     = {{RobotArena} \(\infty\): Scalable Robot Benchmarking via Real-to-Sim Translation},
  author    = {Jangir, Yash and Zhang, Yidi and Yamazaki, Kashu and Zhang, Chenyu and Tu, Kuan-Hsun and Ke, Tsung-Wei and Ke, Lei and Bisk, Yonatan and Fragkiadaki, Katerina},
  booktitle = {International Conference on Learning Representations},
  year      = {2026}
}

@inproceedings{zitkovich2023rt2,
  title     = {{RT-2}: Vision-Language-Action Models Transfer Web Knowledge to Robotic Control},
  author    = {Zitkovich, Brianna and Yu, Tianhe and Xu, Sichun and others},
  booktitle = {Proceedings of the 7th Conference on Robot Learning},
  series    = {Proceedings of Machine Learning Research},
  volume    = {229},
  pages     = {2165--2183},
  year      = {2023},
  url       = {https://proceedings.mlr.press/v229/zitkovich23a.html}
}

@inproceedings{black2025pi0,
  title     = {{$\pi_0$}: A Vision-Language-Action Flow Model for General Robot Control},
  author    = {Black, Kevin and Brown, Noah and Driess, Danny and others},
  booktitle = {Proceedings of Robotics: Science and Systems},
  year      = {2025},
  doi       = {10.15607/RSS.2025.XXI.010},
  url       = {https://roboticsproceedings.org/rss21/p010.html}
}

@inproceedings{yu2020metaworld,
  title = {{Meta-World}: A Benchmark and Evaluation for Multi-Task and Meta Reinforcement Learning},
  author = {Yu, Tianhe and Quillen, Deirdre and He, Zhanpeng and Julian, Ryan and Hausman, Karol and Finn, Chelsea and Levine, Sergey},
  booktitle = {Proceedings of the Conference on Robot Learning},
  series = {Proceedings of Machine Learning Research},
  volume = {100},
  pages = {1094--1100},
  year = {2020},
  url = {https://proceedings.mlr.press/v100/yu20a.html}
}

@inproceedings{gu2023maniskill2,
  title = {{ManiSkill2}: A Unified Benchmark for Generalizable Manipulation Skills},
  author = {Gu, Jiayuan and Xiang, Fanbo and Li, Xuanlin and others},
  booktitle = {International Conference on Learning Representations},
  year = {2023},
  url = {https://arxiv.org/abs/2302.04659}
}

@article{li2024chemistry3d,
  title = {{Chemistry3D}: Robotic Interaction Benchmark for Chemistry Experiments},
  author = {Li, Shoujie and Huang, Yan and Guo, Changqing and Wu, Tong and Zhang, Jiawei and Zhang, Linrui and Ding, Wenbo},
  journal = {arXiv preprint arXiv:2406.08160},
  year = {2024},
  url = {https://arxiv.org/abs/2406.08160}
}

@article{tom2024selfdriving,
  title   = {Self-Driving Laboratories for Chemistry and Materials Science},
  author  = {Tom, Gary and Schmid, Stefan P. and Baird, Sterling G. and Cao, Yang and Darvish, Kourosh and Hao, Han and Lo, Stanley and Pablo-Garc{\'i}a, Sergio and Rajaonson, Ella M. and Skreta, Marta and Yoshikawa, Naruki and Corapi, Samantha and Akkoc, Gun Deniz and Strieth-Kalthoff, Felix and Seifrid, Martin and Aspuru-Guzik, Al{\'a}n},
  journal = {Chemical Reviews},
  volume  = {124},
  number  = {16},
  pages   = {9633--9732},
  year    = {2024},
  doi     = {10.1021/acs.chemrev.4c00055}
}

@misc{lu2026wams,
  title        = {World-Action Models for Robot Learning and Control: A Survey},
  author       = {Lu, Zuxing and Zhai, Hongjia and Wang, Guanzhi and Zeng, Huajian and Yang, Jiaqi and Liu, Jingyu and Cheng, Lei and Zhang, Yuantai and Qiu, Yuheng and Cheng, Zezhou and Laptev, Ivan and Xu, Danfei and Riviere, Benjamin and Loianno, Giuseppe and Xing, Eric and Zuo, Xingxing},
  year         = {2026},
  howpublished = {arXiv:2609.16074}
}

@misc{chu2026openrua,
  title        = {{OpenRUA}: Robot-Use Agents Are Zero-Shot Visuomotor Policies},
  author       = {Chu, Zhaoyang and Barr, Earl T. and Le Goues, Claire and O'Hearn, Peter and Harman, Mark and Sarro, Federica and Ye, He},
  year         = {2026},
  howpublished = {arXiv:2610.02459}
}

@misc{liu2026pipette,
  title        = {{Pipette}: An Embodied Simulation Platform, Benchmark, and Data-Efficient Augmentation Framework for Wet-Lab Robotics},
  author       = {Liu, Zhe and Jin, Huanbo and Du, Zhaohui and Wang, Zhe and Zhou, Dongzhan and Pan, Minting and Xu, He and Li, Peijia and Gu, Jiaming and Lu, Quan and Wang, Qi and Ji, Bin and Xiao, Ting},
  year         = {2026},
  howpublished = {arXiv:2606.12936}
}
\end{document}